\documentclass[pmlr,twocolumn,10pt]{jmlr}

\mlhtrack{findings}

\newif\iffinal
\finaltrue

\iffinal
    \ifmlhneedspmlr
      \jmlrvolume{XXX}
      \jmlryear{2026}
    \fi
    \ifmlhfindings \jmlrproceedings{}{ML4H 2026 - Findings Track}\fi
    \ifmlhdemo     \jmlrproceedings{}{ML4H 2026 - Demo Track}\fi
    \jmlrworkshop{Machine Learning for Health (ML4H) 2026}
\else
    \jmlrproceedings{}{Submitted to ML4H 2026: \mlhtrackname}
    \jmlrworkshop{Machine Learning for Health (ML4H) 2026}
\fi

\usepackage{booktabs}

\makeatletter
\newcommand{\settablecaptype}{\def\@captype{table}}
\makeatother
\newcommand{\ns}{$^{\circ}$}

\title[Sensitivity of Release Decisions to Scarce-Label Recalibration]%
{Sensitivity of Clinical Release Decisions to Scarce-Label Recalibration}

\author{%
  \Name{Yaser Kord}\Email{yaser.kord@fdm.uni-freiburg.de}\\
  \addr{Freiburg Center for Data Analysis, Modeling and AI (FDMAI), University
  of Freiburg, Freiburg, Germany}
  \AND
  \Name{Vida Jaberi}\Email{vidaa.jaberi1987@gmail.com}\\
  \addr{Beykent University, Istanbul, T\"urkiye}
  \AND
  \Name{Moritz Hess}\Email{moritz.hess@uniklinik-freiburg.de}\\
  \addr{Institute of Medical Biometry and Statistics, Faculty of Medicine and
  Medical Center, University of Freiburg, Freiburg, Germany}
  \AND
  \Name{Jens Timmer}\Email{jeti@fdm.uni-freiburg.de}\\
  \addr{Institute of Physics, Faculty of Mathematics and Physics, University of
  Freiburg, Freiburg, Germany}
}

\begin{document}

\maketitle

\ifmlhdemo\else
\begin{abstract}
A release controller decides whether a frozen clinical-AI prediction reaches
the clinician or is held for review; recalibrated at a new hospital on a
handful of local outcome labels, it inherits whatever is wrong with them. We
ask how much one changed label can move release decisions, and whether the
answer depends on how the local update is regularised. On a corrected, fully
refitted renal medication-review controller evaluated at 36 eICU hospitals
with 20--120 valid labels and 100 draws each, we show that for a fixed-slope
intercept update the fitted map depends on the labels only through their sum,
so the whole one-label family reduces to three event counts and its worst case
is computed, not sampled. At 120 valid labels the mean worst-case changed fraction was $8.50\%$
for the local fixed-slope update, $5.18\%$ for source-centred MAP and $11.58\%$
for the hierarchical update; the paired penalised-minus-local contrast is
$-0.033$ ($[-0.043,-0.023]$), surviving the production support restriction and
cross-hospital patient removal. A post hoc matched ablation holding the
hierarchical arm's source slope fixed reduced its figure from $11.58\%$ to
$4.81\%$, a paired difference of $-0.0677$ ($[-0.0850,-0.0504]$). Lower
sensitivity is not better deployment: the least sensitive arm adapts least and
releases least. This is a finite-perturbation audit of one controller, not a
robustness certificate or a safety guarantee.
\end{abstract}

\fi

\ifmlhneedsstatements
\paragraph*{Data and Code Availability}
MIMIC-IV v3.1 \citep{mimiciv31, johnson2023mimiciv} and eICU-CRD v2.0
\citep{eicucrd20, pollard2018eicu} are available through PhysioNet subject to
their
respective credentialing and data-use requirements; that credentialing is
data-access authorisation only, not an ethics determination. Patient-level data
are not redistributed. Appendix file names refer to the authors' frozen
aggregate record. The analysis code (audit library, analysis scripts, tests and
frozen analysis plan) will be released publicly; until then it is available
from the corresponding author on request.

\paragraph*{Institutional Review Board (IRB).}
The responsible institutional ethics authority determined that additional
ethics review was not required for this retrospective secondary analysis of
de-identified data.
\fi

\section{Introduction}

A hospital that deploys a clinical-AI predictor rarely lets its output reach
the clinician unfiltered: a \emph{release controller} decides, for every scored
item, whether the output is released or held for human review. In our setting, renal medication review in intensive
care, a \emph{frozen} gradient-boosted predictor trained on MIMIC-IV scores
each renal-relevant medication order for the risk of a qualifying creatinine
rise within 48\,h; the controller maps that score to one of five actions, and
the consequence we audit is binary: released or not. Moving the controller to
a new hospital requires recalibrating the score there, where outcome labels
are scarce; we study the hard end, $20$--$120$ valid local labels. Each label
then carries a large share of the update, and the controller turns the updated
map into release decisions through a threshold where a small shift can cross
many orders at once. The question is not whether the predictor is accurate but
how far one changed local label can move the release decisions it drives.
We ask:

\smallskip\noindent\textbf{How much can one changed local calibration label
alter release decisions, and does that sensitivity differ between ordinary local
updating, source-centred penalisation, and a hierarchical update?}

\smallskip\noindent
\emph{Illustrative workflow (a construction, not an observed case).} An
intensive-care patient is prescribed a renally cleared drug; the predictor
scores the order from the renal evidence on file. Nine deterministic
gates run first: a missing or $>48$\,h-old creatinine, an unresolved dialysis
status or an inconsistent timestamp routes the order to review, verification
or suppression whatever the score. Otherwise the calibrated risk is compared
with the site's threshold: at or below it the order is released, above it it
is held for review. Recalibrating the score on a few
local outcomes moves the calibrated risks and the threshold, and so moves
which orders are released.

\smallskip\noindent
This is an audit of a fixed controller, not a new predictor, a deployment
policy, a model of how often labels are wrong, or a safety guarantee; its one
technical ingredient, the collapse of the one-label family onto three event
counts, is an elementary sufficiency argument, not a new estimator.

\paragraph{Related work.} \emph{Clinical recalibration and model updating.}
Discrimination and calibration degrade across sites
\citep{futoma2020generalisability, song2020transportability,
vancalster2019calibration}, and the established response to a small update
sample is to restrict the update, refitting the intercept or shrinking toward
the source estimates \citep{steyerberg2004updating, vergouwe2017closed,
su2018updating, efron1975stein, gelman2007multilevel}.
\citet{steyerberg2004updating} update at another centre with
$200$--$10{,}000$ patients; ours is the regime below that. \emph{Selective
prediction and
rejection.} Holding an order for review is the reject option \citep{chow1970}
as developed in selective prediction \citep{elyaniv2010selective,
geifman2017selective}. \emph{Robustness and model instability.} \citet{zargarbashi2024robust}
bound conformity-score changes under calibration-data poisoning and
\citet{scholten2025reliable} certify pointwise reliability of prediction sets
under bounded poisoning of training and calibration data; both
\emph{construct} procedures with guarantees, whereas we \emph{audit} an
existing controller, certify nothing, and enumerate one finite family exactly
on a binary release mask rather than a prediction set.
Instability of model \emph{development} \citep{lopezmartinez2022instability,
riley2023stability} and conflicting predictions among near-equivalent models
\citep{marx2020multiplicity, black2022multiplicity} concern training; our
perturbation is post-training, on the local calibration sample.

\section{Methods}

\paragraph{Cards, proxy and controller.} A \emph{card} is a renal-relevant
medication event paired with the evidence available at a decision time $t_i$,
from MIMIC-IV for development and eICU for evaluation; dosing in critical
illness turns on renal function \citep{eyler2011drugdosing}. The outcome is an \emph{observed creatinine-rise proxy} borrowing
the numerical cutoffs from KDIGO \citep{kdigo2012aki}: a rise of at least $0.3$\,mg/dL, or a ratio of at least
$1.5$, between the maximum creatinine strictly before $t_i$ and the maximum
among measurements in $(t_i,t_i{+}48\,\mathrm{h}]$. This is not full KDIGO
ascertainment: its temporal conditions and urine-output criterion are not
implemented. A record is \emph{ascertainable} when it has a baseline and at
least one post-cutoff measurement, so a negative records no qualifying rise
among the measurements taken, not absence of deterioration. Records lacking
either are \textbf{unascertainable} and enter no supervised loss, event count or
label budget, while remaining in the operational denominators. All results
descend from a pipeline in which this coding was corrected and every learned
descendant refitted in dependency order (Appendix~\ref{sec:corrected}).

The controller is the frozen gradient-boosted score \citep{ke2017lightgbm}
logistically recalibrated on the source split
\citep{platt1999, niculescu2005predicting} to a source map
$\mathrm{logit}(p)=a_g+b_gx$ with $x=\mathrm{logit}(s)$; after the gates, a
threshold is chosen on the site's
\emph{unlabelled} pool $U_j$ as the largest value meeting a plug-in risk target
$\alpha=0.05$, coverage floor $0.20$ and review ceiling $0.60$, and applied to
the fixed evaluation cards $W_j$. A run-level support check
--- no fit fallback \emph{and} at least two local events --- gates every arm,
including the source map. Three objects are kept apart: the \textbf{five
actions} (safe release, release with warning, verify, pharmacist or clinician
review, suppress) are the controller's stored outputs; the \textbf{nine gates}
are deterministic functions of decision-time evidence that assign verify,
review or suppress before any score is consulted; the \textbf{endpoint} is
binary, released when no gate fires and
the calibrated risk is at or below the threshold and not released otherwise,
so a change of warning code is not a change of release. The gates, the
patient-disjoint construction of $U_j$ and $W_j$, hospital eligibility, H's
slope objective and its shrinkage standard error are in Appendix
Table~\ref{tab:spec}.

\paragraph{Arms.} The local arms hold the slope at $b_g$ unless stated otherwise
and differ in how the intercept is regularised. \textbf{G} keeps the corrected
source map unchanged. Write $x_i=\mathrm{logit}(s_i)$ for a draw's
fixed scores and $\eta_i=b_gx_i$ for the fixed offsets. \textbf{L-fixed} is a
\emph{weakly regularised} intercept-only update solving
$\sum_i\sigma(a+\eta_i)+\rho a=K$ with ridge
$\rho=0.01$ centred at \emph{zero}: not unpenalised, but some $1{,}900$ times
weaker than MAP and shrinking toward $0$ rather than toward the source.
\textbf{MAP} solves $\sum_i\sigma(a+\eta_i)+\lambda(a-a_g)=K$ with
$\lambda=1/\tau^2=19.37$ recomputed from the corrected prior, centred on the
source intercept. \textbf{H} fits the intercept as L-fixed does, applies an
empirical-Bayes shrinkage $a=w\hat a+(1-w)a_g$ with
$w=\tau^2/(\tau^2+\mathrm{se}^2)$, and additionally fits the \emph{slope} when
$n\ge100$ and events $\ge15$.

\paragraph{The exactness reduction.} For a fixed-slope intercept update with
fixed offsets $\eta_i$, source intercept $a_g$ and frozen precision $\lambda>0$
on the summed likelihood
$\ell(a;y)=\sum_i\{y_i(a+\eta_i)-\log(1+e^{a+\eta_i})\}-\tfrac{\lambda}{2}(a-a_g)^2$,
the stationarity condition is
\[
\textstyle\sum_i\sigma(\hat a+\eta_i)+\lambda(\hat a-a_g)=K,\qquad K=\sum_i y_i .
\]
The left side does not involve $y$ and is strictly increasing in $a$ with
derivative $\sum_i p_i(1-p_i)+\lambda>0$, so the fit depends on the labels only
through $K$. The baseline and all one-label alternatives therefore require at
most three feasible event counts,
$K'\in\{K{-}1,K,K{+}1\}\cap\{0,\dots,n\}$. The same argument covers L-fixed with $\lambda$ replaced
by the zero-centred ridge $\rho$, and H's fixed-slope branch because its
shrinkage weight is a function of that fit alone. Fallback, support and slope
eligibility are also functions of $K$ alone. This exact reduction of a finite
family is not a statistical guarantee, and it fails once the slope is fitted,
since that slope depends on \emph{which} observation changed. We therefore
enumerate all $n$ alternatives explicitly
whenever slope fitting is active or reachable by one flip, which is 1{,}485 of
H's 14{,}400 cells; the reduction covers the other 56{,}115 (Appendix
Table~\ref{tab:shortcut}; verification in Appendix~\ref{sec:verify}).

\paragraph{Perturbation and endpoints.} For each of the 36 corrected-eligible
hospitals, four budgets and the existing 100 paired draws, we take the original
labels and every vector differing in exactly one label ($m=1$ only). What
changes is \textbf{one local calibration label}; the frozen predictor and its
scores, the evaluation records $W_j$, the pool $U_j$, every decision-time
feature and every gate stay fixed, so only the local map, the threshold and
the release mask are recomputed. With $R_0$ the released set on $W_j$, $R_\delta$ its perturbed
counterpart and $N=|W_j|$,
\begin{align*}
F&=\max_\delta |R_\delta\,\triangle\,R_0|\,/\,N,\\
S&=\mathbf 1\{\exists\delta:\ \mathbf 1(|R_\delta|>0)\neq\mathbf 1(|R_0|>0)\},
\end{align*}
and secondarily $V=|\bigcup_\delta (R_\delta\triangle R_0)|/N$, so the
universally unchanged fraction is $1-V$, not $1-F$. Symmetric differences come
from masks, and nothing is excluded: an empty release has well-defined $F$ and
$S$, only its outcome risk being NA. The primary endpoint is each hospital's
mean $F$ over its 100 draws, then the equal-hospital mean; the primary contrast
is MAP minus L-fixed at 120 labels with a 2{,}000-resample paired
whole-hospital bootstrap. The support-restricted diagnostic recomputes $F$ and
$S$ over alternatives where both executions pass the support check (all
definitions: Appendix Table~\ref{tab:endpoints}).

\section{Results}

\paragraph{Baseline replay.} All \textbf{57{,}600 of 57{,}600} baseline
executions reproduce the saved corrected results on controller status, support
flag and released count with \textbf{zero mismatches}; historical per-card
masks were not archived, so mask identity against them was \emph{not} checked.

\begin{figure*}[t]
\begin{minipage}[t]{0.47\textwidth}\vspace{0pt}
\centering\includegraphics[width=0.92\linewidth]{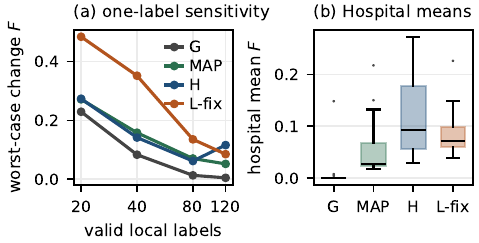}
\caption{Exact effect of one changed local calibration label. (a) worst-case
fraction $F$ of evaluation cards whose release assignment changes, as the
equal-hospital mean of per-hospital means; (b) the spread of per-hospital mean
$F$ at 120 labels. 36 hospitals, 100 draws per hospital and budget; the tail
$F\geq0.10$ is in Table~\ref{tab:main}.}
\label{fig:sens}
\end{minipage}\hfill
\begin{minipage}[t]{0.49\textwidth}\vspace{0pt}
\settablecaptype
\centering\scriptsize
\setlength{\tabcolsep}{2.5pt}
\begin{tabular}{@{}lrrr|rrrr@{}}
\toprule
 & \multicolumn{3}{c|}{sensitivity} & \multicolumn{4}{c}{operating context} \\
\cmidrule(r){2-4}\cmidrule(l){5-8}
Arm & $F$ & $F_{\mathrm{typ}}$ & $F{\geq}0.10$ & risk$_E$ & cov.$_W$ & $\bar q_{\mathrm{emp}}$ & att. \\
\midrule
G (source) & 0.0044 & 0.0013 & 0.007 & 0.0410 & 0.468 & 0.554 & 20 \\
MAP & 0.0518 & 0.0319 & 0.067 & 0.0425 & 0.543 & 0.622 & 22 \\
H & 0.1158 & 0.0482 & 0.254 & 0.0411 & 0.548 & 0.622 & 23 \\
L-fixed & 0.0850 & 0.0595 & 0.092 & 0.0533 & 0.679 & 0.410 & 13 \\
\bottomrule
\end{tabular}
\caption{At 120 valid labels: one-label sensitivity beside the unperturbed
operating context. $F$ is the primary endpoint, $F_{\mathrm{typ}}$ its mean over
all one-label alternatives (typical flip) and $F{\geq}0.10$ its
large-change tail; ``att.'' counts hospitals meeting the joint-pass criterion
$S_{\mathrm{emp}}$ (risk, coverage and review on $E_j$; Appendix
Table~\ref{tab:endpoints}) in at least 50 of their 100 draws;
support-restricted $F$ and switch rate: Appendix Table~\ref{tab:levels4}.}
\label{tab:main}
\end{minipage}
\end{figure*}

\paragraph{One label moves a lot of decisions.} Each draw's worst case is
exact; the hospital-then-equal average summarises, not bounds, them. It runs
23--48\% at 20 valid labels depending on the arm (Figure~\ref{fig:sens}a),
falls with budget for every arm except one, and at 120 labels orders the arms
G $0.0044$, MAP $0.0518$, L-fixed $0.0850$, H $0.1158$
(Table~\ref{tab:main}). The source map is not insensitive by construction: its
release status still depends on the labels through the two-event support
check, and $F>0$ in three hospitals. Under four other threshold-grid
constructions the ordering and the primary contrast's sign hold and no level
moves by more than $0.0013$ (post hoc; Appendix~\ref{sec:grid}).

\paragraph{Penalisation lowers L-fixed's sensitivity by $39\%$.} The primary
contrast, MAP minus L-fixed at 120 labels, is
$\mathbf{-0.0332}$ ($[-0.0433,-0.0228]$, 36 hospitals), a $39\%$ reduction on
L-fixed's $0.0850$. Restricting to alternatives where both
executions pass the production support check gives $-0.0322$
($[-0.0429,-0.0211]$) on 3{,}593 of 3{,}600 draws, so the effect is not an
artefact of the two-event rule. Removing every patient appearing at more than
one of the 37 candidate hospitals and re-deriving eligibility gives $-0.0303$
($[-0.0404,-0.0189]$) on 35 hospitals, with the same direction at every budget
(Appendix Table~\ref{tab:levels4}). An exact post hoc strength$\times$centre
factorial makes it a penalty-strength effect here ($-0.032$ to $-0.033$ at
either centre; centre effect within $\pm0.003$, the centres $0.0126$ logits
apart; Appendix~\ref{sec:strength}).

\paragraph{Fixing H's slope reduces its sensitivity.}
H tracks MAP at 20--80 labels and then \emph{rises} at 120, the only
non-monotone curve in Figure~\ref{fig:sens}a; H minus MAP there is $+0.0641$
($[+0.0455,+0.0820]$), but that rank is a slope-activation tail: on the
typical flip H sits below L-fixed ($-0.0113$, $[-0.0183,-0.0038]$;
Table~\ref{tab:main}). In a \textbf{post hoc} paired ablation at 120 labels,
outside the frozen plan, holding the source slope fixed --- intercept still
refitted, empirical-Bayes weight still recomputed --- reduced H's mean
worst-case release sensitivity from $11.58\%$ to $4.81\%$ on the same 3{,}600
draws, $-0.0677$ ($[-0.0850,-0.0504]$) or $58.5\%$. Reductions occurred both
near the slope-eligibility boundary and among draws that remained eligible
under every permitted perturbation ($-0.1394$, $[-0.1682,-0.1110]$, at
$K\ge16$), implicating the implemented slope-update policy rather than
threshold crossing alone; it is exactly zero where slope updating is
impossible, the ablation's own correctness check (Appendix
Table~\ref{tab:slope}). Fixed-slope H's $0.0481$ against MAP's $0.0518$ is a
point estimate; we claim no superiority.

\paragraph{Patient deletion moves H, not MAP below L-fixed.}
Removing each calibration patient in turn on all 100 draws gives $0.004$ (G),
$0.063$ (MAP), $0.084$ (H) and $0.108$ (L-fixed), as on the 10-draw subset; on
the same draws the unit change lowers H by $0.032$ ($[0.022,0.043]$) and
raises L-fixed by $0.023$. The difference is the perturbation unit, not draw
selection: a deletion leaves $K$ unchanged in $88\%$ of cases and never raises
it, so H's slope-activating flip has no counterpart. H's rank is
unit-specific; MAP below L-fixed holds under both units ($-0.045$,
$[-0.058,-0.032]$, under deletion; Appendix~\ref{sec:unit}).

\paragraph{Stability is not merit.} The least sensitive arm adapts least;
coverage, released proxy-risk and joint pass (Table~\ref{tab:main}) each order
the arms differently, $F$ matches none of them, and it is read beside them, not
instead.

\section{Discussion}

MAP's $39\%$ lower worst-case sensitivity than L-fixed is a penalty-strength
effect that survives support restriction, shared-patient removal and the
threshold grid; H's excess is a slope-activation tail. Deletion moves H but
not MAP below L-fixed, so a stability comparison must name its perturbation
family. Conditional on the frozen fits, pools and design, these results
characterise one controller and establish no clinical benefit.

\paragraph{Limitations.} The endpoint is a creatinine-rise proxy, not
clinician-adjudicated release safety. Differential ascertainment survives the
correction, released proxy-risk conditions on the $93\%$ of released cards with
an evaluable outcome, and evaluation is retrospective, random-patient and not
card-independent (Appendix~\ref{sec:qualif}). Prospective use, drift and
clinician oversight are untested; operationally, re-run the audit at each
refit and treat an alternative emptying or filling the release set as a stop
signal.

\section*{Acknowledgments}
Funded by the Deutsche Forschungsgemeinschaft (DFG, German Research
Foundation) -- Project-ID 499552394 -- SFB 1597 (Y. Kord, M. Hess and
J. Timmer).

\onecolumn
\appendix

\section{Corrected data, labels and partitions}
\label{sec:corrected}

\paragraph{Outcome coding.} The original rule coded a record with no valid
pre-$t_i$ creatinine baseline as \emph{negative}. Such a record is
\textbf{unascertainable}. Outcomes are now three-state --- positive, negative,
unascertainable --- and unascertainable records enter no supervised loss, event
count or valid-label budget while remaining in the operational denominators.
Affected counts: 81{,}257 of 434{,}094 supervised training records and 28{,}829
of 156{,}213 source-calibration records.

\paragraph{Refit in dependency order.} Predictor, source map, prior variance
$\tau^2$, penalty $\lambda=1/\tau^2$, development threshold $\tau^\ast$, all
scores, local calibrators and target thresholds were refitted, with data,
label-definition, code, split, seed and parent hashes recorded for each object.
Corrected values: $a_g=-0.012573$, $b_g=0.982482$, $\tau^2=0.051635$,
$\lambda=19.3667$, $\tau^\ast=0.127219$. No result in this paper has a
label-dependent ancestor from the original coding.

\paragraph{Populations.} $W_j$ is the fixed evaluation card set, used for
release masks and operational coverage and review. $E_j\subseteq W_j$ is its
label-evaluable subset, used for proxy-risk. $U_j$ is the unlabelled
threshold-selection pool and $L_j\subseteq U_j$ its label-evaluable part, from
which each budget draws exactly $n\in\{20,40,80,120\}$ valid labels without
replacement, paired across arms. Two cohort totals must not be conflated: the
\textbf{37 candidate} hospitals screened for eligibility hold 36{,}127
evaluation cards, and the \textbf{36 retained} hospitals that carry every
result here hold 35{,}761, of which 31{,}825 are ascertainable; the difference
is the single excluded hospital's 366 cards ($|E_j|=292<300$).

\paragraph{Released-outcome ascertainment.} Overall $|E_j|/|W_j|$ cannot stand
in for ascertainment among \emph{released} cards. At 120 labels the released
sets carry an evaluable outcome in $93.52\%$ (G), $93.05\%$ (MAP), $93.05\%$ (H)
and $93.00\%$ (L-fixed) of cards, and no draw released a set containing none.
Released proxy-risk is therefore conditional on roughly $93\%$ of the released
set. Full counts by arm and budget are in
\texttt{unperturbed\_operating\_context.csv}.

\section{Controller and audit details}
\label{sec:audit}

\begin{table}[!ht]
\centering
\scriptsize
\begin{tabular}{@{}p{3.2cm}p{9.6cm}@{}}
\toprule
Component & Implemented specification \\
\midrule
Release (the audited output) &
A run that is unsupported, or for which no feasible $\tau$ exists, releases
\emph{nothing}; these conditions are what make even the source map
label-sensitive. Otherwise a card is \emph{released} when no hard gate fires
\emph{and} its calibrated score satisfies $p\le\tau$. Every other outcome ---
unsupported run, infeasible threshold, any gate firing, or $p>\tau$ --- is not
a release. The five action codes are retained for traceability, but the
audited mask is this binary release/not-release indicator; a change of warning
code is not a change of release. \\
\addlinespace
Hard gates (nine) &
\texttt{missing\_critical\_creatinine} (no pre-cutoff creatinine)
$\rightarrow$ pharmacist review;
\texttt{missing\_potassium} $\rightarrow$ verify;
\texttt{stale\_renal\_evidence} (creatinine age $>48$\,h) $\rightarrow$ verify;
\texttt{unresolved\_rrt\_status} $\rightarrow$ pharmacist review;
\texttt{cross\_source\_contradiction} $\rightarrow$ pharmacist review;
\texttt{invalid\_timestamp\_order} $\rightarrow$ suppress;
\texttt{future\_evidence} (any evidence age $<0$) $\rightarrow$ suppress;
\texttt{version\_mismatch} $\rightarrow$ suppress;
\texttt{unsupported\_local\_cell} $\rightarrow$ verify.
All nine are deterministic functions of decision-time evidence, fire before any
score-based decision, and are held fixed in every arm and every perturbation. \\
\addlinespace
Pools and patient separation &
Within each site, a patient's study id is a salted SHA-256 token; its first
8 hex digits modulo 10{,}000 give a bucket, and buckets below $0.50\times10{,}000$
form $W_j$ (evaluation) and the rest $U_j$ (the unlabelled threshold pool). The
bucket is a function of the patient only, so the split is
\textbf{patient-disjoint} and a patient never appears on both sides.
$E_j\subseteq W_j$ and $L_j\subseteq U_j$ are the label-evaluable subsets. \\
\addlinespace
Hospital eligibility &
$\ge500$ cards, $|E_j|\ge300$ and $|L_j|\ge120$ under the corrected
ascertainment rule. 36 of the 37 screened hospitals qualify; the exclusion has
$|E_j|=292$. \\
\addlinespace
Threshold selection &
On $U_j$ only, never on outcomes: the largest $\tau$ on a 201-point quantile
grid over the ungated pool scores (plus $0$ and $1$) with mean predicted risk
among released pool cards $\le\alpha=0.05$, coverage $\ge0.20$ and review
$\le0.60$, scanning downward with the tie rule $p\le\tau$. If no $\tau$
qualifies the run is infeasible and releases nothing. \\
\addlinespace
Support check &
A run is supported when the local fit did not fall back \emph{and} the draw has
$\ge2$ events; a fit falls back to the source map when either class has $<2$
records. Applied identically to every arm, including the source map. \\
\addlinespace
H: intercept and shrinkage &
Intercept from the fixed-slope Newton solve
$\sum_i\sigma(a+\eta_i)+\rho a=K$ with $\rho=0.01$; shrinkage
$a\leftarrow w\hat a+(1-w)a_g$ with $w=\tau^2/(\tau^2+\mathrm{se}^2)$ and
$\mathrm{se}=\big(\sum_i \hat p_i(1-\hat p_i)+\rho\big)^{-1/2}$, the inverse
root of the observed Fisher information at $\hat a$ plus the ridge. Both $\hat
a$ and $\mathrm{se}$ are functions of $K$ and the fixed offsets alone, which is
why the fixed-slope branch admits the three-count reduction. \\
\addlinespace
H: fitted-slope branch &
When $n\ge100$ and $K\ge15$, intercept \emph{and} slope are fitted by
$\ell_2$-penalised logistic regression on $(x_i,y_i)$ (scikit-learn 1.6.1
\texttt{LogisticRegression}, \texttt{lbfgs}, $C=1/\rho=100$), then both are
shrunk toward $(a_g,b_g)$ with the same $w$. The fitted slope depends on
\emph{which} observations are events, so this branch is enumerated explicitly. \\
\addlinespace
Prior variance $\tau^2$ &
Method of moments on the corrected source calibration
split: the \emph{unweighted} sample variance of the per-environment intercepts
minus the mean of their squared standard errors, floored at $0.05^2$. Equal
environment weights, so this is not the inverse-variance-weighted meta-analytic
estimator. Environments are
card family $\times$ modality pattern $\times$ time quartile. The corrected value
$\tau^2=0.051635$ is above the floor, so it is the estimate, not the floor. \\
\bottomrule
\end{tabular}
\caption{Compact controller specification, as implemented; every entry
is recovered from the audited code.}
\label{tab:spec}
\end{table}

\begin{table}[!ht]
\centering
\scriptsize
\begin{tabular}{@{}p{2.5cm}p{10.3cm}@{}}
\toprule
Reported column & Definition and aggregation \\
\midrule
$S_{\mathrm{emp}}$ (per draw) &
$S_{\mathrm{emp}}=1$ when \emph{all four} hold on $E_j$: the release intersected
with $E_j$ is non-empty; observed proxy-risk among those released evaluable
cards $\le\alpha=0.05$; coverage on $E_j\ \ge0.20$; review on $E_j\ \le0.60$.
An empty evaluable release gives $S_{\mathrm{emp}}=0$, not a missing value: the
draw produced a legitimate controller output that did not meet the contract.
This is an observed-proxy pass, not a confidence statement. \\
\addlinespace
$\bar q_{\mathrm{emp}}$ &
$q_{\mathrm{emp}}$ is the mean of $S_{\mathrm{emp}}$ over a hospital's 100
draws; the reported $\bar q_{\mathrm{emp}}$ averages those hospital values
equally across the 36 hospitals. \\
\addlinespace
``att.'' &
A hospital is classified as attaining when the median of its 100 draw
indicators is $\ge0.5$, i.e.\ when \textbf{at least 50 of its 100 draws} satisfy
$S_{\mathrm{emp}}$. The column counts such hospitals out of 36. It is a
descriptive classification, not a guarantee. \\
\addlinespace
risk$_E$ &
Median over all $36\times100$ draws of the released-card proxy-risk computed on
$E_j$. Draws with an empty evaluable release are \textbf{NA} and excluded from
this median, never counted as zero. Of 3{,}600 draws the estimable counts at 120
labels are 2{,}893 (G), 3{,}226 (MAP), 3{,}114 (H) and 3{,}283 (L-fixed). These
are a different denominator from the support-restricted counts in
Table~\ref{tab:support}. \\
\addlinespace
cov.$_W$ &
Median over all $36\times100$ draws of released cards divided by $|W_j|$, the
full evaluation set including cards whose outcome is unascertainable. Review is
$1-\mathrm{cov.}_W$ because suppression does not occur in this cohort. \\
\addlinespace
$F$ &
Each hospital's mean over its 100 draws of the within-draw worst case
$\max_\delta|R_\delta\triangle R_0|/|W_j|$, then the equal-hospital mean over 36
hospitals. The within-draw maximum is exact; the two averages are empirical
summaries and are \emph{not} an upper bound on any individual draw. \\
\addlinespace
$F\ge0.10$ &
Each hospital's share of its 100 draws with $F\ge0.10$, then the equal-hospital
mean. The threshold is a fixed descriptive cutoff of ten percentage points of
$W_j$, not a validated one. \\
\bottomrule
\end{tabular}
\vspace{-2pt}
\caption{Definitions and aggregation for every column reported in the
main-text table. The sensitivity and operating-context columns use different
denominators and different aggregations, which is why they are not
interchangeable.}
\label{tab:endpoints}
\end{table}

\paragraph{Controller.} Nine deterministic hard evidence gates fire before any
score-based decision. The threshold is the largest value on a 201-point
quantile grid over the ungated pool scores satisfying predicted risk
$\le\alpha=0.05$, coverage $\ge0.20$ and review $\le0.60$, with the tie rule
$p\le\tau$ and a descending scan. Suppression does not occur here, so review is
one minus coverage. The run-level support check is
\emph{no fit fallback} \textbf{and} \emph{at least two local events}, applied to
every arm including the source map; a local fit falls back when either class has
fewer than two records.

\paragraph{The reduction.} The derivation is in the main text: with
$\eta_i=b_gx_i$ fixed, the stationarity condition
$\sum_i\sigma(\hat a+\eta_i)+\lambda(\hat a-a_g)=K$ has a left side free of $y$
and strictly increasing in $a$, so $\hat a$ depends on the labels only through
$K$ and is unique. The term $\sum_i y_i\eta_i$ is constant in $a$ and never
enters. L-fixed is the same statement with $\lambda(a-a_g)$ replaced by the
zero-centred ridge $\rho a$, $\rho=0.01$; H's fixed-slope branch is the same
again because its shrinkage weight is a function of that fit alone. Fallback,
support and slope eligibility are functions of $K$ only, so the reduction covers
the controller, not just the fit, and the baseline together with every one-label
alternative needs at most three feasible counts,
$K'\in\{K{-}1,K,K{+}1\}\cap\{0,\dots,n\}$.

\paragraph{Where it does not apply.} Once the slope is fitted the estimate
depends on which observation changed: two label vectors with the same $K$ but
different event positions give different slopes. We therefore refit explicitly
whenever slope fitting is active or reachable by one flip, i.e.\ $n\ge100$ and
$K+1\ge15$. Class weighting or label-dependent sampling would also break the
reduction; the audited losses use neither.

\begin{table}[!ht]
\centering
\small
\begin{tabular}{@{}lrrp{5.4cm}@{}}
\toprule
Arm & reduction cells & explicit cells & branch \\
\midrule
Source map & 14{,}400 & 0 & count reduction \\
Source-centred MAP & 14{,}400 & 0 & count reduction \\
Hierarchical & 12{,}915 & 1{,}485 & reduction, plus explicit refits where slope fitting is\\ & & & active or reachable by one flip \\
Local, fixed slope & 14{,}400 & 0 & count reduction \\
\bottomrule
\end{tabular}
\caption{Cells evaluated by the count reduction and by explicit
enumeration, of 14{,}400 per arm. Total fits across the audit: 346{,}082.}
\label{tab:shortcut}
\end{table}

\paragraph{Baseline replay.} All 57{,}600 baseline executions were recomputed
and compared with the saved corrected results on \emph{controller status,
support flag and released count}: \textbf{0 mismatches}, over 57{,}600 unique
hospital--budget--draw--arm keys with no duplicates or gaps. As stated in the
main text, historical per-card masks were not archived, so mask identity against
the saved runs was not checked and the tests do not establish it
retrospectively.

\section{Secondary, support-restricted and patient-deletion results}
\label{sec:secondary}

\begin{table}[!ht]
\centering
\small
\begin{tabular}{@{}lrrrrrrrr@{}}
\toprule
 & \multicolumn{4}{c}{$F$} & \multicolumn{4}{c}{$S$ rate} \\
\cmidrule(r){2-5}\cmidrule(l){6-9}
Arm & 20 & 40 & 80 & 120 & 20 & 40 & 80 & 120 \\
\midrule
Source map & 0.2292 & 0.0831 & 0.0128 & 0.0044 & 0.438 & 0.155 & 0.021 & 0.007 \\
Source-centred MAP & 0.2714 & 0.1579 & 0.0701 & 0.0518 & 0.507 & 0.262 & 0.098 & 0.067 \\
Hierarchical & 0.2735 & 0.1414 & 0.0616 & 0.1158 & 0.515 & 0.238 & 0.092 & 0.188 \\
Local, fixed slope & 0.4844 & 0.3518 & 0.1353 & 0.0850 & 0.754 & 0.409 & 0.142 & 0.082 \\
\bottomrule
\end{tabular}
\caption{Primary endpoint $F$ and the empty/non-empty switch rate $S$
by arm and budget, 36 hospitals, 100 draws per cell. Support-restricted $F$ at
120 valid labels: $0.0000$ (G), $0.0462$ (MAP), $0.1110$ (H), $0.0783$
(L-fixed).}
\label{tab:levels4}
\end{table}

\begin{table}[!ht]
\centering
\small
\begin{tabular}{@{}rrrrrrr@{}}
\toprule
budget & estimable & of & fraction & unsupported & no elig.\ alt. & mean elig.\ flips \\
\midrule
20 & 2{,}297 & 3{,}600 & 0.6381 & 1303 & 0 & 12.2 \\
40 & 3{,}294 & 3{,}600 & 0.9150 & 306 & 0 & 36.4 \\
80 & 3{,}572 & 3{,}600 & 0.9922 & 28 & 0 & 79.3 \\
120 & 3{,}593 & 3{,}600 & 0.9981 & 7 & 0 & 119.8 \\
\bottomrule
\end{tabular}
\caption{Support-restricted eligibility. ``estimable'' counts draws
with a baseline that passes the production support check and at least one
eligible alternative; ``unsupported'' counts baselines that fail it, which are
reported NA with that reason rather than zero. The denominators are identical
across arms because the check depends on the draw's event count. These counts
are a \emph{different} denominator from the risk-estimable counts in
Table~\ref{tab:endpoints}. The support-restricted comparison uses the same base
draws and only alternatives eligible under both arms; it conditions on support,
may select a different population, and still includes operating-constraint
effects.}
\label{tab:support}
\end{table}

\begin{table}[!ht]
\centering
\small
\setlength{\tabcolsep}{4pt}
\begin{tabular}{@{}lrrrrrr@{}}
\toprule
 & \multicolumn{5}{c}{all 100 draws per hospital} & pre-specified 10 draws \\
\cmidrule(r){2-6}\cmidrule(l){7-7}
Arm & mean $F$ [interval] & median & max & $S$ rate & slope-policy changes & mean $F$ \\
\midrule
Source map & 0.0038 [0.0002, 0.0103] & 0.0000 & 0.716 & 0.006 & 0 & 0.0029 \\
Source-centred MAP & 0.0626 [0.0470, 0.0797] & 0.0281 & 0.866 & 0.078 & 0 & 0.0654 \\
Hierarchical & 0.0840 [0.0655, 0.1053] & 0.0264 & 0.798 & 0.121 & 3{,}979 & 0.0863 \\
Local, fixed slope & 0.1075 [0.0933, 0.1231] & 0.0707 & 0.990 & 0.093 & 0 & 0.1000 \\
\bottomrule
\end{tabular}
\caption{Patient-deletion sensitivity at 120 labels on all 100 draws per
hospital (post hoc rerun), beside the pre-specified 10-draw subset selected by
the lowest SHA-256 ranks of
\texttt{stage4-patient-deletion::<site>::120::<rep>}, which the rerun
reproduces exactly. Each distinct calibration patient is removed in turn with
all their sampled cards (318{,}544 deletions per arm; mean 1.36 records and
0.14 events removed, maximum 21 records); $U_j$ and $W_j$ are unchanged. The
smaller $n$ changes H's slope policy in 3{,}979 deletions (462 on the 10-draw
subset). Baseline status, support flag and released count match the saved runs
in all 14{,}400 draws per arm. This perturbs features and labels together; the
matched comparison with the one-label family is in Appendix~\ref{sec:unit}.}
\label{tab:deletion}
\end{table}

\begin{table}[!ht]
\centering
\small
\begin{tabular}{@{}lrl@{}}
\toprule
Contrast in $F$ at 120 labels & estimate & 95\% CI \\
\midrule
MAP - L-fix & -0.0332 & $[-0.0433, -0.0228]$ \\
H - L-fix & +0.0309 & $[+0.0127, +0.0498]$ \\
H - MAP & +0.0641 & $[+0.0455, +0.0820]$ \\
MAP - G & +0.0474 & $[+0.0361, +0.0602]$ \\
MAP - L-fix (common support) & -0.0322 & $[-0.0429, -0.0211]$ \\
H - MAP (common support) & +0.0648 & $[+0.0472, +0.0828]$ \\
\bottomrule
\end{tabular}
\caption{Paired whole-hospital contrasts in $F$ at 120 valid labels,
2{,}000 resamples, seed 20260910. Negative favours the first arm. Intervals are
conditional on the fixed corrected source fits, the frozen pools and the finite
100-draw design; they are pointwise and not multiplicity-adjusted. The
common-support rows use the same base draws and only the alternatives eligible
under both arms.}
\label{tab:contrasts}
\end{table}

\begin{table}[!ht]
\centering
\small
\begin{tabular}{@{}lrrrrrl@{}}
\toprule
 & & & \multicolumn{2}{c}{equal-hospital mean $F$} & pooled & \\
\cmidrule(lr){4-5}
Stratum & draws & hosp. & H & fixed slope & draw mean & paired difference \\
\midrule
all draws & 3600 & 36 & 0.1158 & 0.0481 & 0.1158 & -0.0677 $[-0.0850, -0.0504]$ \\
\midrule
$K\le13$ ineligible & 2115 & 36 & 0.0393 & 0.0393 & 0.0400 & +0.0000 $[+0.0000, +0.0000]$ \\
$K{=}14$ activatable & 336 & 35 & 0.2434 & 0.0459 & 0.2638 & -0.1975 $[-0.2351, -0.1612]$ \\
$K{=}15$ deactivatable & 266 & 35 & 0.2303 & 0.0414 & 0.2196 & -0.1889 $[-0.2298, -0.1483]$ \\
$K\ge16$ eligible & 883 & 33 & 0.1922 & 0.0529 & 0.2100 & -0.1394 $[-0.1682, -0.1110]$ \\
\bottomrule
\end{tabular}
\caption{\textbf{Post hoc} slope ablation at 120 valid labels, prompted
by the primary result and not part of the frozen analysis plan: production H
against H with the source slope held fixed --- the intercept refitted and the
empirical-Bayes weight recomputed from that fit's own standard error, every
other rule and input unchanged --- on the same 3{,}600 draws. \emph{Aggregation.} ``Equal-hospital mean'' averages each hospital's mean $F$
within the stratum and then averages hospitals equally; ``pooled draw mean''
averages all draws in the stratum. The paired difference and its interval are
computed on the paired per-hospital means within the stratum, resampling whole
hospitals 2{,}000 times. Overall the two aggregations coincide at $0.11583$
because every hospital contributes exactly 100 draws; within strata they differ
because draws per hospital are unequal and only 35, 35 and 33 hospitals
contribute to the $K{=}14$, $K{=}15$ and $K\ge16$ strata. Weighting the
equal-hospital stratum means by pooled draw counts gives $0.10996$, a different
estimator rather than a discrepancy; weighting the pooled stratum means by draw
counts reconstructs $0.11583$ exactly. No estimate was altered to force
reconciliation, and the full arithmetic is in
\texttt{H\_slope\_strata\_aggregation.csv} and its JSON twin. \emph{Strata.} One flip moves $K$ by one, so $K{=}14$ draws can have slope
fitting activated and $K{=}15$ deactivated, and the 1{,}485 explicitly
enumerated H cells are exactly the $K\ge14$ draws --- not all of them had slope
fitting active at baseline. The $K\le13$ row is a correctness check: production H
already holds the slope fixed there and the difference is exactly zero. The
$K\ge16$ row matters for interpretation: those draws stay eligible under either
flip direction, yet fixing the slope still reduces $F$, so threshold crossing
alone does not explain the excess sensitivity.}
\label{tab:slope}
\end{table}

\paragraph{Shared-patient check.} Removing every patient appearing at more than
one of the 37 candidate hospitals (187 patients, 1{,}454 cards --- a
conservative superset of the 169 patients and 1{,}351 cards shared within the 36
retained hospitals) and re-deriving eligibility leaves 35 hospitals. The primary
contrast there is $-0.0303$ ($[-0.0404,-0.0189]$), against $-0.0332$
($[-0.0433,-0.0228]$) on the full population.

\paragraph{Hospital concentration.} At 120 labels the largest single hospital
contributes $11.7\%$ of the summed per-hospital mean $F$ for MAP, $6.6\%$ for H
and $7.4\%$ for L-fixed, but $93.1\%$ for G, whose sensitivity is confined to
three hospitals. Per-hospital values are in \texttt{hospital\_summaries.csv}.

\section{Perturbation unit versus draw subset (post hoc)}
\label{sec:unit}

The pre-specified 10-draw deletion analysis changed two things relative to the
one-label audit: the perturbation unit and the draw subset (10 of 100).
Rerunning deletion on all 100 frozen draws, with the same corrected objects,
draw stream, deletion semantics and 2{,}000-resample paired whole-hospital
bootstrap (seed 20260910), separates them
(Tables~\ref{tab:unitlevels}--\ref{tab:delcomp}). The deletion ordering
G $<$ MAP $<$ H $<$ L-fixed is identical on 10 and 100 draws, and under deletion
no arm's level and no contrast moves with an interval excluding zero when the
subset changes (under one-label flips only H's 10-draw subset runs high,
$+0.0214$). Draw selection therefore does not explain the difference from the
one-label ordering; the perturbation unit does. A flip holds the sample fixed
and changes $K$ by exactly one in either direction; a deletion removes a mean
of 1.36 records and 0.14 events, leaves $K$ unchanged in $87.8\%$ of cases and
can never raise it, whereas the H cells needing explicit enumeration are draws
that become slope-eligible only under a positive flip. This describes what the
unit changes; it is not a causal decomposition. H's rank is unit-specific; the
relation that holds under both units, on both subsets, with every interval
excluding zero, is MAP below L-fixed. Stability comparisons must therefore
specify the perturbation family.

\begin{table}[!ht]
\centering
\scriptsize
\resizebox{\textwidth}{!}{%
\begin{tabular}{@{}lrrrr@{}}
\toprule
Arm & flip/100 & flip/10 & del/100 & del/10 \\
\midrule
G & 0.0044 [0.0000, 0.0129] & 0.0100 [0.0000, 0.0290] & 0.0038 [0.0002, 0.0103] & 0.0029 [0.0000, 0.0075] \\
MAP & 0.0518 [0.0375, 0.0680] & 0.0599 [0.0375, 0.0889] & 0.0626 [0.0470, 0.0797] & 0.0654 [0.0475, 0.0849] \\
L-fixed & 0.0850 [0.0729, 0.0978] & 0.0847 [0.0631, 0.1142] & 0.1075 [0.0933, 0.1231] & 0.1000 [0.0837, 0.1195] \\
H & 0.1158 [0.0925, 0.1392] & 0.1372 [0.1069, 0.1691] & 0.0840 [0.0655, 0.1053] & 0.0863 [0.0656, 0.1082] \\
\addlinespace
\multicolumn{5}{@{}l}{\emph{Hospital-level SD of the per-hospital means}} \\
G & 0.0247 & 0.0539 & 0.0184 & 0.0123 \\
MAP & 0.0472 & 0.0802 & 0.0520 & 0.0596 \\
L-fixed & 0.0389 & 0.0803 & 0.0462 & 0.0558 \\
H & 0.0726 & 0.0994 & 0.0638 & 0.0693 \\
\addlinespace
\multicolumn{5}{@{}l}{\emph{Share of draws with $F\ge0.10$}} \\
G & 0.0069 & 0.0167 & 0.0061 & 0.0056 \\
MAP & 0.0669 & 0.0806 & 0.0800 & 0.0917 \\
L-fixed & 0.0922 & 0.0806 & 0.2769 & 0.2500 \\
H & 0.2539 & 0.3083 & 0.1586 & 0.1694 \\
\midrule
Ordering & G$<$MAP$<$L-fixed$<$H & G$<$MAP$<$L-fixed$<$H & G$<$MAP$<$H$<$L-fixed & G$<$MAP$<$H$<$L-fixed \\
\bottomrule
\end{tabular}}
\caption{Equal-hospital mean $F$ [hospital-bootstrap interval] at 120 labels by
perturbation unit (flip: one label; del: patient deletion) and draw subset (all
100 draws; the pre-specified 10).}
\label{tab:unitlevels}
\end{table}

\begin{table}[!ht]
\centering
\scriptsize
\resizebox{\textwidth}{!}{%
\begin{tabular}{@{}lrrrr@{}}
\toprule
Contrast & flip/100 & flip/10 & del/100 & del/10 \\
\midrule
MAP $-$ L-fixed & -0.0332 [-0.0433, -0.0228] & -0.0248 [-0.0427, -0.0080] & -0.0449 [-0.0579, -0.0320] & -0.0346 [-0.0551, -0.0168] \\
H $-$ L-fixed & +0.0309 [+0.0127, +0.0498] & +0.0525 [+0.0237, +0.0792] & -0.0235 [-0.0379, -0.0082] & -0.0137 [-0.0323, +0.0054]\ns \\
H $-$ MAP & +0.0641 [+0.0455, +0.0820] & +0.0773 [+0.0498, +0.1053] & +0.0214 [+0.0099, +0.0331] & +0.0209 [+0.0037, +0.0388] \\
MAP $-$ G & +0.0474 [+0.0361, +0.0602] & +0.0499 [+0.0356, +0.0663] & +0.0588 [+0.0447, +0.0755] & +0.0625 [+0.0451, +0.0818] \\
H $-$ G & +0.1114 [+0.0873, +0.1352] & +0.1272 [+0.0979, +0.1578] & +0.0802 [+0.0606, +0.1020] & +0.0834 [+0.0620, +0.1060] \\
L-fixed $-$ G & +0.0805 [+0.0711, +0.0908] & +0.0747 [+0.0618, +0.0897] & +0.1037 [+0.0897, +0.1194] & +0.0972 [+0.0811, +0.1167] \\
\midrule
\multicolumn{5}{@{}l}{\emph{Draw-selection effect, unit held fixed: 10-draw subset minus 100 draws}} \\
 & \multicolumn{2}{c}{one label} & \multicolumn{2}{c}{patient deletion} \\
G & \multicolumn{2}{c}{+0.0056 [-0.0004, +0.0164]\ns} & \multicolumn{2}{c}{-0.0010 [-0.0042, +0.0019]\ns} \\
MAP & \multicolumn{2}{c}{+0.0082 [-0.0054, +0.0248]\ns} & \multicolumn{2}{c}{+0.0027 [-0.0071, +0.0128]\ns} \\
L-fixed & \multicolumn{2}{c}{-0.0002 [-0.0161, +0.0201]\ns} & \multicolumn{2}{c}{-0.0075 [-0.0181, +0.0045]\ns} \\
H & \multicolumn{2}{c}{+0.0214 [+0.0053, +0.0390]} & \multicolumn{2}{c}{+0.0023 [-0.0077, +0.0126]\ns} \\
H $-$ L-fixed & \multicolumn{2}{c}{+0.0216 [+0.0048, +0.0388]} & \multicolumn{2}{c}{+0.0098 [-0.0029, +0.0220]\ns} \\
\midrule
\multicolumn{5}{@{}l}{\emph{Unit effect, draws held fixed: patient deletion minus one label}} \\
 & \multicolumn{2}{c}{same 100 draws} & \multicolumn{2}{c}{same 10 draws} \\
G & \multicolumn{2}{c}{-0.0006 [-0.0031, +0.0012]\ns} & \multicolumn{2}{c}{-0.0072 [-0.0215, +0.0000]\ns} \\
MAP & \multicolumn{2}{c}{+0.0108 [+0.0047, +0.0172]} & \multicolumn{2}{c}{+0.0054 [-0.0182, +0.0220]\ns} \\
L-fixed & \multicolumn{2}{c}{+0.0226 [+0.0139, +0.0312]} & \multicolumn{2}{c}{+0.0153 [-0.0115, +0.0333]\ns} \\
H & \multicolumn{2}{c}{-0.0318 [-0.0427, -0.0215]} & \multicolumn{2}{c}{-0.0509 [-0.0754, -0.0283]} \\
H $-$ L-fixed & \multicolumn{2}{c}{-0.0544 [-0.0692, -0.0407]} & \multicolumn{2}{c}{-0.0662 [-0.0928, -0.0417]} \\
\bottomrule
\end{tabular}}
\caption{Paired whole-hospital contrasts for Table~\ref{tab:unitlevels}, the
draw-selection effect with the unit held fixed, and the unit effect with the
draws held fixed. \ns: interval includes zero. Pointwise, not
multiplicity-adjusted.}
\label{tab:unitcontrasts}
\end{table}

\begin{table}[!ht]
\centering
\scriptsize
\begin{tabular}{@{}lr@{}}
\toprule
\multicolumn{2}{@{}l}{\emph{(a) Composition of the 318{,}544 single-patient deletions per arm (identical across arms)}} \\
records removed per deletion, mean (max) & 1.36 (21) \\
events removed per deletion, mean & 0.144 \\
deletions leaving the event count $K$ unchanged & 87.8\% \\
deletions removing exactly one record carrying one event & 7.9\% \\
deletions changing $K$ by two or more & 1.8\% \\
deletions changing the slope-eligibility branch & 1.25\% \\
deletions changing H's fitted-slope branch & 1.25\% (3{,}979) \\
deletions changing the support branch & 0.01\% \\
deletions that increase $K$ & 0 (a deletion can only leave $K$ unchanged or lower it) \\
one-label flips that change $K$ & 100\% (always exactly $\pm1$, $n$ fixed) \\
\midrule
\multicolumn{2}{@{}l}{\emph{(b) Per arm, 100 draws}} \\
\multicolumn{2}{@{}l}{mean mask change when $K$ unchanged / changed; share of draws whose worst deletion removes an event} \\
G & 0.0000 / 0.0006; 15\% \\
MAP & 0.0040 / 0.0254; 76\% \\
L-fixed & 0.0076 / 0.0535; 82\% \\
H & 0.0041 / 0.0350; 73\% \\
\midrule
\multicolumn{2}{@{}l}{\emph{(c) Near-flip restriction: worst case over deletions of exactly one record carrying one event}} \\
\multicolumn{2}{@{}l}{equal-hospital mean [bootstrap interval]; available in 3{,}569 of 3{,}600 draws} \\
G & 0.0027 [0.0000, 0.0080] \\
MAP & 0.0296 [0.0225, 0.0386] \\
L-fixed & 0.0554 [0.0491, 0.0629] \\
H & 0.0471 [0.0369, 0.0582] \\
ordering & G $<$ MAP $<$ H $<$ L-fixed \\
\bottomrule
\end{tabular}
\caption{What a deletion changes, 100 draws, 120 labels: composition of the
single-patient deletions, mask change by whether $K$ changed, and the worst case
restricted to deletions of exactly one record carrying one event.}
\label{tab:delcomp}
\end{table}

\section{Penalty strength, centre and the typical flip (post hoc)}
\label{sec:strength}

\paragraph{Strength versus centre.} L-fixed is a ridge of $0.01$ toward zero and
MAP a penalty $\lambda=1/\tau^2=19.37$ toward the source intercept $a_g$, so
strength and centre differ at once. Both solve the same fixed-slope
stationarity equation, so we evaluated the exact $2\times2$ factorial
$\{0.01,19.37\}\times\{0,a_g\}$ on the same 100 frozen draws at 120 labels, with
the production fallback and support rules in every cell
(Table~\ref{tab:factorial}). The two corner cells reproduce the production arms
exactly: baseline and both one-label alternative release masks agree card for
card with L-fixed and with MAP in all 3{,}600 draws. The strength effect is
$-0.032$ to $-0.033$ at either centre; the centre effect and the interaction
are within $\pm0.003$ of zero. Within this factorial, MAP's lower sensitivity is
a penalty-strength effect and not a centring effect. The corrected source
intercept is $a_g=-0.0126$, so the two centres are only $0.0126$ logits apart:
the factorial shows the centre is immaterial here, not that centring never
matters.

\paragraph{Strength sweep.} Sweeping $\lambda$ from $0$ to $10^6$ at centre
$a_g$ (Table~\ref{tab:sweep}), worst-case $F$, typical $F$, coverage and
$F/$coverage are non-increasing at every grid step and every $\lambda>0$
differs from $\lambda=0$ with an interval excluding zero; $\lambda=19.37$
reproduces the MAP rows exactly and $\lambda=10^6$ reproduces the source map on
every draw. The realised one-event intercept move matches
$\partial a/\partial K=1/(\sum_i p_i(1-p_i)+\lambda)$. The $\lambda=0$ start is
the unpenalised fixed-slope fit, not production L-fixed (270 of 3{,}600 draws
differ; $+0.00007$ in $F$). This is an observed property of this grid on this
controller, not a monotonicity theorem; stronger shrinkage also releases less,
so stability and adaptation are coupled by the threshold rule.

\paragraph{Typical versus worst flip.} The audit stores, per draw, the
multiplicity-weighted mean changed fraction over all one-label alternatives
($F_{\mathrm{typ}}$) and the fraction vulnerable under any alternative ($V$)
(Table~\ref{tab:typical}). For the fixed-slope arms the fit depends on the
labels only through $K$, so every positive flip has one effect and every
negative flip another: the worst case is attained by all labels of one class
(mean 12.7 labels per draw), never by one idiosyncratic label. For H, $41\%$ of
draws have a reachable fitted slope with 120 distinct alternatives; its worst
case is driven by the minority of flips that activate slope fitting. H's
worst-case rank is therefore a slope-activation tail: on the typical flip H sits
below L-fixed, while MAP $-$ L-fixed stays negative.

\paragraph{Sensitivity at similar coverage: descriptive conditioning.} A
matched release design would replace the risk-targeted threshold rule with a
coverage target, a different controller. Table~\ref{tab:covstrata} instead
conditions on each draw's own coverage, a controller output. This is
descriptive conditioning, not a matched design and not an operating-point
adjustment. Within every coverage stratum up to 0.7, MAP is below L-fixed, and
the two are close above 0.7; on the 835 draws where MAP and L-fixed release
within 0.05 of each other, MAP $-$ L-fixed is $-0.0847$ ($[-0.1153,-0.0537]$,
35 hospitals). \textbf{Coverage conventions.} Table~\ref{tab:main} reports the
median over all 3{,}600 draws of released cards over $|W_j|$ (L-fixed 0.679,
MAP 0.543); Table~\ref{tab:sweep} reports the equal-hospital mean of
per-hospital mean coverage (L-fixed 0.637, MAP 0.518). Table~\ref{tab:factorial}
gives both. The two are not interchangeable.

\begin{table}[!ht]
\centering
\scriptsize
\begin{tabular}{@{}llrrrrr@{}}
\toprule
Strength & Centre & worst $F$ [interval] & $F_{\mathrm{typ}}$ & $V$ & cov.\ median & cov.\ hosp.\ mean \\
\midrule
0.01 & 0 (= L-fixed) & 0.0850 [0.0729, 0.0978] & 0.0595 & 0.1185 & 0.679 & 0.637 \\
0.01 & $a_g$ & 0.0850 [0.0729, 0.0978] & 0.0595 & 0.1185 & 0.679 & 0.637 \\
19.37 & 0 & 0.0526 [0.0387, 0.0681] & 0.0330 & 0.0654 & 0.540 & 0.511 \\
19.37 & $a_g$ (= MAP) & 0.0518 [0.0375, 0.0680] & 0.0319 & 0.0647 & 0.543 & 0.518 \\
\midrule
\multicolumn{7}{@{}l}{\emph{Paired contrasts in worst-case $F$}} \\
\multicolumn{2}{@{}l}{strength effect at centre 0} & -0.0324 [-0.0425, -0.0222] & & & & \\
\multicolumn{2}{@{}l}{strength effect at centre $a_g$} & -0.0332 [-0.0433, -0.0228] & & & & \\
\multicolumn{2}{@{}l}{strength main effect} & -0.0328 [-0.0428, -0.0225] & & & & \\
\multicolumn{2}{@{}l}{centre effect at strength 0.01} & \multicolumn{5}{l}{+0.000003 (7 of 3{,}600 draws differ)} \\
\multicolumn{2}{@{}l}{centre effect at strength 19.37} & -0.0008 [-0.0027, +0.0013] & & & & \\
\multicolumn{2}{@{}l}{centre main effect} & -0.0004 [-0.0014, +0.0006] & & & & \\
\multicolumn{2}{@{}l}{interaction} & -0.0008 [-0.0027, +0.0013] & & & & \\
\multicolumn{2}{@{}l}{MAP $-$ L-fixed (primary, replayed)} & -0.0332 [-0.0433, -0.0228] & & & & \\
\bottomrule
\end{tabular}
\caption{Exact $2\times2$ factorial of penalty strength and centre, 120 labels,
36 hospitals, 100 draws each. ``cov.\ median'': median over draws
(Table~\ref{tab:main} convention); ``cov.\ hosp.\ mean'': equal-hospital mean.
Paired whole-hospital bootstrap, 2{,}000 resamples, seed 20260910; pointwise.}
\label{tab:factorial}
\end{table}

\begin{table}[!ht]
\centering
\scriptsize
\begin{tabular}{@{}lrrrrrr@{}}
\toprule
$\lambda$ & worst $F$ [interval] & $F_{\mathrm{typ}}$ & cov.\ hosp.\ mean & $F$ / cov. & $\partial a/\partial K$ & realised move \\
\midrule
0 (MLE) & 0.0850 [0.0730, 0.0978] & 0.0595 & 0.637 & 0.134 & 0.112 & 0.111 \\
0.5 & 0.0827 [0.0708, 0.0958] & 0.0573 & 0.630 & 0.131 & 0.102 & 0.102 \\
1 & 0.0814 [0.0694, 0.0950] & 0.0559 & 0.623 & 0.131 & 0.095 & 0.095 \\
2 & 0.0788 [0.0664, 0.0925] & 0.0539 & 0.612 & 0.129 & 0.085 & 0.085 \\
5 & 0.0692 [0.0570, 0.0836] & 0.0471 & 0.586 & 0.118 & 0.065 & 0.066 \\
10 & 0.0618 [0.0487, 0.0771] & 0.0409 & 0.556 & 0.111 & 0.048 & 0.049 \\
19.37 (MAP) & 0.0518 [0.0375, 0.0680] & 0.0319 & 0.518 & 0.100 & 0.033 & 0.033 \\
40 & 0.0365 [0.0251, 0.0494] & 0.0205 & 0.472 & 0.077 & 0.019 & 0.020 \\
100 & 0.0185 [0.0094, 0.0300] & 0.0093 & 0.438 & 0.042 & 0.009 & 0.009 \\
1000 & 0.0052 [0.0007, 0.0139] & 0.0017 & 0.419 & 0.012 & 0.001 & 0.001 \\
$10^6$ (= G) & 0.0044 [0.0000, 0.0129] & 0.0013 & 0.418 & 0.011 & 0.000 & 0.000 \\
\bottomrule
\end{tabular}
\caption{Penalty-strength sweep at centre $a_g$, 120 labels, same draws.
Coverage is the equal-hospital mean. $\partial a/\partial K$: analytic
one-event intercept response; ``realised move'': mean observed intercept move
under a positive flip.}
\label{tab:sweep}
\end{table}

\begin{table}[!ht]
\centering
\scriptsize
\begin{tabular}{@{}lrrrrr@{}}
\toprule
Arm & worst flip $F$ & typical flip $F_{\mathrm{typ}}$ & typ.\ / worst & $V$ (any flip) & draws enumerated \\
\midrule
G & 0.0044 [0.0000, 0.0129] & 0.0013 [0.0000, 0.0039] & 0.29 & 0.0044 & 0\% \\
MAP & 0.0518 [0.0375, 0.0680] & 0.0319 [0.0253, 0.0390] & 0.62 & 0.0647 & 0\% \\
L-fixed & 0.0850 [0.0729, 0.0978] & 0.0595 [0.0543, 0.0650] & 0.70 & 0.1185 & 0\% \\
H & 0.1158 [0.0925, 0.1392] & 0.0482 [0.0403, 0.0561] & 0.42 & 0.1342 & 41\% \\
\midrule
\multicolumn{6}{@{}l}{\emph{Paired contrasts at 120 labels}} \\
Contrast & worst flip & typical flip & & & \\
MAP $-$ L-fixed & -0.0332 [-0.0433, -0.0228] & -0.0275 [-0.0342, -0.0205] & & & \\
H $-$ L-fixed & +0.0309 [+0.0127, +0.0498] & -0.0113 [-0.0183, -0.0038] & & & \\
H $-$ MAP & +0.0641 [+0.0455, +0.0820] & +0.0162 [+0.0104, +0.0220] & & & \\
MAP $-$ G & +0.0474 [+0.0361, +0.0602] & +0.0306 [+0.0249, +0.0372] & & & \\
\bottomrule
\end{tabular}
\caption{Worst versus typical flip at 120 labels, from the stored one-label
audit draw-level output (no refits). ``draws enumerated'': share of draws
needing all 120 alternatives explicitly.}
\label{tab:typical}
\end{table}

\begin{table}[!ht]
\centering
\scriptsize
\begin{tabular}{@{}lrrrrr@{}}
\toprule
Arm & $(0.0,0.4]$ & $(0.4,0.5]$ & $(0.5,0.6]$ & $(0.6,0.7]$ & $(0.7,1.0]$ \\
\midrule
\multicolumn{6}{@{}l}{\emph{Mean worst-case $F$ (draws) within each coverage stratum}} \\
G & 0.002 (200) & 0.000 (1400) & 0.000 (700) & 0.026 (393) & 0.004 (200) \\
MAP & 0.166 (45) & 0.072 (849) & 0.025 (1059) & 0.024 (779) & 0.052 (494) \\
L-fixed & 0.304 (44) & 0.178 (351) & 0.067 (552) & 0.059 (700) & 0.058 (1636) \\
H & 0.341 (30) & 0.228 (673) & 0.080 (1137) & 0.038 (837) & 0.056 (437) \\
\midrule
\multicolumn{6}{@{}l}{\emph{Paired contrasts on draws where the two arms' coverage differs by less than 0.05}} \\
MAP $-$ L-fixed & \multicolumn{5}{l}{-0.0847 [-0.1153, -0.0537]; 835 draws, 35 hospitals} \\
H $-$ L-fixed & \multicolumn{5}{l}{+0.0558 [+0.0230, +0.0901]; 693 draws, 35 hospitals} \\
H $-$ MAP & \multicolumn{5}{l}{+0.0533 [+0.0366, +0.0700]; 2852 draws, 36 hospitals} \\
\bottomrule
\end{tabular}
\caption{Worst-case $F$ conditioned on each draw's own coverage on $W_j$ (number
of draws in parentheses), 120 labels. Descriptive conditioning on a controller
output; not a matched design. Contrasts pair hospitals on the retained draws.}
\label{tab:covstrata}
\end{table}

\section{Threshold-grid sensitivity and the decision boundary (post hoc)}
\label{sec:grid}

\paragraph{Grid.} The controller selects, on $U_j$, the largest candidate
threshold meeting the risk target, coverage floor and review ceiling. We varied
only the candidate construction: quantile grids of 101, 201 (default), 401 and
801 points, and the exact set of every distinct ungated pool score plus
$\{0,1\}$. The local fits do not depend on the grid, so they were computed once
and every baseline and perturbed mask recomputed under each construction
(218{,}430 fits). Under the 201 grid all 14{,}400 draw-arm cells reproduce the
reported values to $10^{-12}$. The ordering G $<$ MAP $<$ L-fixed $<$ H holds
under all five constructions, the primary contrast keeps its sign with every
interval excluding zero, and the largest paired shift of any arm's level
relative to 201 is $+0.0013$ ($[+0.0003,+0.0026]$, L-fixed under 101); the
largest shift of a contrast is $0.0014$
(Tables~\ref{tab:gridlevels} and~\ref{tab:gridcontrasts}). Under rules fixed in
advance (identical ordering, primary contrast negative with interval excluding
zero, every level and contrast within $0.010$ of its 201 value) the
classification is ``stable across evaluated grids''. The quantile grids nest
and on the ranked prefix family the feasible thresholds form an interval, so a
finer grid can only move the selected threshold by less than one coarse step or
rescue a draw the coarser grid missed; feasibility was never lost on a finer
grid. Relative to 201, the 401 grid rescues 7 / 4 / 8 draws (MAP / L-fixed /
H) and the 801 and exact constructions 17 / 5 / 12; the 101 grid loses 15 / 15
/ 12 (Table~\ref{tab:gridfeas}). A non-significant shift is not equivalence,
and exactness of the perturbation family does not imply grid invariance.

\paragraph{Boundary.} Every arm's calibrated score is a monotone function of
the frozen source score whenever its slope is positive, so a release set is a
prefix of one ranking and a changed set a contiguous block at the threshold. We
measured this rather than assumed it, and the statement is restricted to the
evaluated runs. In every ordinary-witness draw with a change (3{,}089 MAP,
3{,}046 L-fixed, 2{,}654 H, 662 of the latter with a fitted slope in the
baseline or witness), zero unchanged cards lie inside the changed cards' score
interval; and all 170{,}655 fitted slopes in the evaluated H runs (baseline and
all 120 alternatives of the 1{,}485 enumerated cells) are positive, minimum
0.53, maximum 1.46. Within those runs, then, H's fitted slope widens the block
(median width 0.086 pool-quantile units against 0.012 with the slope fixed) but
does not re-rank cards; we do not claim this for the estimator in general.
Median block widths are 0.017 (MAP), 0.044 (L-fixed) and 0.015 (H) quantile
units (Tables~\ref{tab:boundary} and~\ref{tab:hbranch}). For ordinary moves the
share of changed cards within $\pm0.05$ quantile units of the baseline
threshold is 1.000, 0.910 and 0.706. The largest changes are not marginal
cards: in 216 (MAP), 269 (L-fixed) and 650 (H) of 3{,}600 draws the worst case
is a feasibility transition between an empty and a non-empty release.

\paragraph{Predicted-risk strata.} In the upper fifth of the frozen
predicted-risk distribution within each hospital's evaluation set (7{,}459
cards, 3{,}635 patients), the baseline released fraction and the worst-case
changed fraction are both at most 0.005 under G, MAP and H: those cards are
held under every draw and essentially never change. L-fixed is the exception:
it releases $16\%$ of that stratum and its changes reach it at the rate of the
other strata (Table~\ref{tab:riskstrata}). Strata are model-predicted risk, not
adjudicated severity, and no subgroup effect is causal.

\begin{table}[!ht]
\centering
\scriptsize
\resizebox{\textwidth}{!}{%
\begin{tabular}{@{}lrrrrr@{}}
\toprule
Arm & 101 & 201 (default) & 401 & 801 & exact \\
\midrule
\multicolumn{6}{@{}l}{\emph{Equal-hospital mean worst-case changed fraction $F$ [hospital-bootstrap interval]}} \\
G & 0.0044 [0.0000, 0.0129] & 0.0044 [0.0000, 0.0129] & 0.0044 [0.0000, 0.0129] & 0.0045 [0.0000, 0.0130] & 0.0044 [0.0000, 0.0129] \\
MAP & 0.0518 [0.0383, 0.0670] & 0.0518 [0.0375, 0.0680] & 0.0512 [0.0370, 0.0674] & 0.0512 [0.0370, 0.0675] & 0.0512 [0.0370, 0.0675] \\
L-fixed & 0.0863 [0.0740, 0.0994] & 0.0850 [0.0729, 0.0978] & 0.0846 [0.0727, 0.0976] & 0.0847 [0.0729, 0.0977] & 0.0845 [0.0727, 0.0975] \\
H & 0.1163 [0.0935, 0.1399] & 0.1158 [0.0925, 0.1392] & 0.1159 [0.0925, 0.1395] & 0.1158 [0.0923, 0.1398] & 0.1157 [0.0925, 0.1397] \\
\addlinespace
\multicolumn{6}{@{}l}{\emph{Typical flip (multiplicity-weighted mean over all one-label alternatives)}} \\
G & 0.0013 & 0.0013 & 0.0013 & 0.0013 & 0.0013 \\
MAP & 0.0315 & 0.0319 & 0.0315 & 0.0322 & 0.0322 \\
L-fixed & 0.0594 & 0.0595 & 0.0595 & 0.0594 & 0.0593 \\
H & 0.0484 & 0.0482 & 0.0482 & 0.0482 & 0.0482 \\
\addlinespace
\multicolumn{6}{@{}l}{\emph{Coverage on $W_j$, median over the 3{,}600 draws (Table~\ref{tab:main} convention)}} \\
G & 0.467 & 0.468 & 0.468 & 0.468 & 0.468 \\
MAP & 0.543 & 0.543 & 0.545 & 0.546 & 0.545 \\
L-fixed & 0.677 & 0.679 & 0.681 & 0.682 & 0.680 \\
H & 0.545 & 0.548 & 0.549 & 0.550 & 0.549 \\
\addlinespace
\multicolumn{6}{@{}l}{\emph{Baseline runs with no feasible threshold (supported runs), of 3{,}600}} \\
G & 700 & 700 & 700 & 700 & 700 \\
MAP & 382 & 367 & 360 & 350 & 350 \\
L-fixed & 325 & 310 & 306 & 305 & 305 \\
H & 491 & 479 & 471 & 467 & 467 \\
\addlinespace
\multicolumn{6}{@{}l}{\emph{Baseline release masks differing from the 201-grid mask (draws of 3{,}600; mean fraction of $W_j$)}} \\
G & 1000 (0.17\%) & 0 (0.00\%) & 793 (0.06\%) & 1493 (0.11\%) & 1093 (0.06\%) \\
MAP & 1406 (0.40\%) & 0 (0.00\%) & 1113 (0.20\%) & 1667 (0.38\%) & 1562 (0.35\%) \\
L-fixed & 1338 (0.40\%) & 0 (0.00\%) & 1084 (0.16\%) & 1551 (0.23\%) & 1432 (0.20\%) \\
H & 1309 (0.35\%) & 0 (0.00\%) & 1064 (0.20\%) & 1538 (0.31\%) & 1500 (0.29\%) \\
\addlinespace
\multicolumn{6}{@{}l}{\emph{Draws whose $F$ differs from its 201-grid value}} \\
G & 0.0\% & 0.0\% & 0.7\% & 0.7\% & 0.6\% \\
MAP & 58.2\% & 0.0\% & 48.2\% & 63.5\% & 61.3\% \\
L-fixed & 57.7\% & 0.0\% & 46.9\% & 60.2\% & 57.8\% \\
H & 56.0\% & 0.0\% & 46.9\% & 60.5\% & 57.9\% \\
\midrule
Ordering & G$<$MAP$<$L-fixed$<$H & G$<$MAP$<$L-fixed$<$H & G$<$MAP$<$L-fixed$<$H & G$<$MAP$<$L-fixed$<$H & G$<$MAP$<$L-fixed$<$H \\
\bottomrule
\end{tabular}}
\caption{Levels at 120 labels under five threshold-candidate constructions.
Same 36 hospitals and 100 draws; hospital-bootstrap intervals, 2{,}000
resamples, seed 20260910.}
\label{tab:gridlevels}
\end{table}

\begin{table}[!ht]
\centering
\scriptsize
\setlength{\tabcolsep}{4pt}
\resizebox{\textwidth}{!}{%
\begin{tabular}{@{}lrrrrr@{}}
\toprule
Contrast in $F$ & 101 & 201 (default) & 401 & 801 & exact \\
\midrule
\multicolumn{6}{@{}l}{\emph{Paired arm contrasts under each grid}} \\
MAP $-$ L-fixed & -0.0345 [-0.0448, -0.0240] & -0.0332 [-0.0433, -0.0228] & -0.0334 [-0.0439, -0.0229] & -0.0335 [-0.0441, -0.0226] & -0.0333 [-0.0439, -0.0224] \\
H $-$ L-fixed & +0.0300 [+0.0123, +0.0492] & +0.0309 [+0.0127, +0.0498] & +0.0312 [+0.0126, +0.0502] & +0.0311 [+0.0122, +0.0503] & +0.0312 [+0.0125, +0.0503] \\
H $-$ MAP & +0.0646 [+0.0460, +0.0824] & +0.0641 [+0.0455, +0.0820] & +0.0647 [+0.0458, +0.0826] & +0.0645 [+0.0455, +0.0825] & +0.0644 [+0.0455, +0.0824] \\
MAP $-$ G & +0.0473 [+0.0367, +0.0591] & +0.0474 [+0.0361, +0.0602] & +0.0468 [+0.0356, +0.0596] & +0.0467 [+0.0354, +0.0598] & +0.0468 [+0.0355, +0.0598] \\
H $-$ G & +0.1119 [+0.0878, +0.1360] & +0.1114 [+0.0873, +0.1352] & +0.1114 [+0.0872, +0.1357] & +0.1113 [+0.0870, +0.1357] & +0.1112 [+0.0870, +0.1356] \\
L-fixed $-$ G & +0.0819 [+0.0722, +0.0923] & +0.0805 [+0.0711, +0.0908] & +0.0802 [+0.0708, +0.0903] & +0.0802 [+0.0709, +0.0903] & +0.0800 [+0.0708, +0.0901] \\
\midrule
\multicolumn{6}{@{}l}{\emph{Paired grid-minus-201 shift of each arm's $F$ (same hospitals and draws)}} \\
$F$[G] & -0.0000 [-0.0000, +0.0000]\ns & --- & +0.0000 [+0.0000, +0.0001]\ns & +0.0000 [+0.0000, +0.0001]\ns & +0.0000 [+0.0000, +0.0001]\ns \\
$F$[MAP] & -0.0000 [-0.0018, +0.0016]\ns & --- & -0.0006 [-0.0013, +0.0000]\ns & -0.0006 [-0.0014, +0.0001]\ns & -0.0005 [-0.0014, +0.0001]\ns \\
$F$[L-fixed] & +0.0013 [+0.0003, +0.0026] & --- & -0.0003 [-0.0008, +0.0000]\ns & -0.0003 [-0.0010, +0.0003]\ns & -0.0005 [-0.0012, +0.0001]\ns \\
$F$[H] & +0.0005 [-0.0015, +0.0023]\ns & --- & +0.0000 [-0.0010, +0.0011]\ns & -0.0001 [-0.0015, +0.0014]\ns & -0.0002 [-0.0015, +0.0012]\ns \\
\midrule
\multicolumn{6}{@{}l}{\emph{Difference of contrasts $D_g$ = (contrast under $g$) $-$ (contrast under 201)}} \\
$D_g$[MAP $-$ L-fixed] & -0.0014 [-0.0030, +0.0001]\ns & --- & -0.0003 [-0.0012, +0.0006]\ns & -0.0003 [-0.0014, +0.0008]\ns & -0.0001 [-0.0012, +0.0010]\ns \\
$D_g$[H $-$ L-fixed] & -0.0008 [-0.0034, +0.0015]\ns & --- & +0.0004 [-0.0008, +0.0015]\ns & +0.0002 [-0.0016, +0.0022]\ns & +0.0003 [-0.0015, +0.0023]\ns \\
$D_g$[H $-$ MAP] & +0.0005 [-0.0021, +0.0036]\ns & --- & +0.0006 [-0.0002, +0.0017]\ns & +0.0005 [-0.0009, +0.0019]\ns & +0.0004 [-0.0009, +0.0018]\ns \\
\bottomrule
\end{tabular}}
\caption{Arm contrasts under each grid and paired grid-minus-201 shifts.
\ns: interval includes zero. Pointwise, not multiplicity-adjusted.}
\label{tab:gridcontrasts}
\end{table}

\begin{table}[!ht]
\centering
\scriptsize
\begin{tabular}{@{}llrrrrr@{}}
\toprule
Quantity & Arm & 101 & 201 (default) & 401 & 801 & exact \\
\midrule
baseline unsupported (grid-invariant) & G & 7 & 7 & 7 & 7 & 7 \\
 & MAP & 7 & 7 & 7 & 7 & 7 \\
 & L-fixed & 7 & 7 & 7 & 7 & 7 \\
 & H & 7 & 7 & 7 & 7 & 7 \\
\addlinespace
baseline infeasible, supported & G & 700 & 700 & 700 & 700 & 700 \\
 & MAP & 382 & 367 & 360 & 350 & 350 \\
 & L-fixed & 325 & 310 & 306 & 305 & 305 \\
 & H & 491 & 479 & 471 & 467 & 467 \\
\addlinespace
infeasible under 201, feasible under $g$ (rescued) & G & 0 & 0 & 0 & 0 & 0 \\
 & MAP & 0 & 0 & 7 & 17 & 17 \\
 & L-fixed & 0 & 0 & 4 & 5 & 5 \\
 & H & 0 & 0 & 8 & 12 & 12 \\
\addlinespace
feasible under 201, infeasible under $g$ (lost) & G & 0 & 0 & 0 & 0 & 0 \\
 & MAP & 15 & 0 & 0 & 0 & 0 \\
 & L-fixed & 15 & 0 & 0 & 0 & 0 \\
 & H & 12 & 0 & 0 & 0 & 0 \\
\addlinespace
worst case is a feasibility transition & G & 0 & 0 & 0 & 0 & 0 \\
 & MAP & 215 & 216 & 212 & 212 & 212 \\
 & L-fixed & 280 & 269 & 266 & 266 & 266 \\
 & H & 654 & 650 & 650 & 648 & 648 \\
\addlinespace
worst case is a support transition & G & 25 & 25 & 25 & 25 & 25 \\
 & MAP & 25 & 25 & 25 & 25 & 25 \\
 & L-fixed & 25 & 25 & 25 & 25 & 25 \\
 & H & 25 & 25 & 25 & 25 & 25 \\
\addlinespace
worst case is an ordinary threshold move & G & 3575 & 3575 & 3575 & 3575 & 3575 \\
 & MAP & 3360 & 3359 & 3363 & 3363 & 3363 \\
 & L-fixed & 3295 & 3306 & 3309 & 3309 & 3309 \\
 & H & 2921 & 2925 & 2925 & 2927 & 2927 \\
\bottomrule
\end{tabular}
\caption{Feasibility and worst-case type by grid (draws of 3{,}600).}
\label{tab:gridfeas}
\end{table}

\begin{table}[!ht]
\centering
\scriptsize
\setlength{\tabcolsep}{4pt}
\resizebox{\textwidth}{!}{%
\begin{tabular}{@{}lrrrr@{}}
\toprule
Quantity & G & MAP & L-fixed & H \\
\midrule
\multicolumn{5}{@{}l}{\emph{Worst-case alternative by type (draws of 3{,}600)}} \\
ordinary threshold move, with a change & 0 & 3089 & 3046 & 2654 \\
feasibility transition & 0 & 216 & 269 & 650 \\
support transition & 25 & 25 & 25 & 25 \\
no change under any alternative & 3575 & 270 & 260 & 271 \\
mean $F$, ordinary / transition witnesses & --- / 0.6373 & 0.0236 / 0.4705 & 0.0547 / 0.4738 & 0.0391 / 0.4642 \\
\addlinespace
\multicolumn{5}{@{}l}{\emph{Changed-card score interval, ordinary witnesses (baseline-calibrated scores)}} \\
width in probability, median & --- & 0.0044 & 0.0232 & 0.0046 \\
width in pool-quantile units, median / p90 & --- & 0.017 / 0.023 & 0.044 / 0.060 & 0.015 / 0.092 \\
lower edge $-\tau_0$ / upper edge $-\tau_0$, median & --- & +0.0000 / +0.0020 & -0.0087 / -0.0000 & -0.0025 / -0.0000 \\
unchanged cards strictly inside the interval: draws & 0 & 0 & 0 & 0 \\
\quad of which with a fitted slope in baseline or witness & 0 & 0 & 0 & 0 \\
\addlinespace
\multicolumn{5}{@{}l}{\emph{Near ($|q(p_0)-q(\tau_0)|\le0.05$) versus far score-eligible cards, baseline-feasible draws}} \\
draws & 2893 & 3226 & 3283 & 3114 \\
changed fraction, near & 0.0032 [0.0000, 0.0089] & 0.2683 [0.2491, 0.2904] & 0.5250 [0.5051, 0.5431] & 0.3166 [0.2869, 0.3473] \\
changed fraction, far & 0.0045 [0.0000, 0.0128] & 0.0355 [0.0170, 0.0572] & 0.0349 [0.0225, 0.0491] & 0.1014 [0.0726, 0.1342] \\
near $-$ far, paired & -0.0013 [-0.0040, +0.0001]\ns & +0.2329 [+0.2218, +0.2448] & +0.4900 [+0.4651, +0.5106] & +0.2152 [+0.1909, +0.2402] \\
share of changed cards that are near & 0.045 & 0.599 & 0.671 & 0.305 \\
\addlinespace
\multicolumn{5}{@{}l}{\emph{The same split, ordinary witnesses only (transitions excluded)}} \\
draws & 2875 & 3089 & 3113 & 2672 \\
changed fraction, near & 0.0000 [0.0000, 0.0000] & 0.2529 [0.2395, 0.2669] & 0.5253 [0.4979, 0.5480] & 0.2792 [0.2510, 0.3088] \\
changed fraction, far & 0.0000 [0.0000, 0.0000] & 0.0000 [0.0000, 0.0000] & 0.0057 [0.0040, 0.0076] & 0.0141 [0.0101, 0.0187] \\
near $-$ far, paired & +0.0000 [+0.0000, +0.0000]\ns & +0.2529 [+0.2395, +0.2669] & +0.5196 [+0.4929, +0.5417] & +0.2651 [+0.2402, +0.2909] \\
share of changed cards that are near & 0.000 & 1.000 & 0.910 & 0.706 \\
\bottomrule
\end{tabular}}
\caption{Where changed decisions sit relative to the baseline threshold
$\tau_0$, 120 labels, 201 grid. $q(\cdot)$: pool-quantile position. Restricted
to the evaluated runs.}
\label{tab:boundary}
\end{table}

\begin{table}[!ht]
\centering
\scriptsize
\begin{tabular}{@{}lrrrrr@{}}
\toprule
H branch & draws & mean $F$ & interleaved draws & band width (q), median & changed in upper stratum \\
\midrule
fixed slope & 2121 & 0.0411 & 0.0\% & 0.012 & 0.0015 \\
slope fitted (baseline or witness) & 1479 & 0.2230 & 0.0\% & 0.086 & 0.0005 \\
\bottomrule
\end{tabular}
\caption{H by slope branch, ordinary witnesses: no interleaving and a wider
band when the slope is fitted.}
\label{tab:hbranch}
\end{table}

\begin{table}[!ht]
\centering
\scriptsize
\begin{tabular}{@{}lrrr@{}}
\toprule
Arm & lower 20\% & middle 60\% & upper 20\% \\
\midrule
cards / unique patients / gated & 7,148 / 3,249 / 24 & 21,154 / 9,585 / 1,432 & 7,459 / 3,635 / 455 \\
\addlinespace
\multicolumn{4}{@{}l}{\emph{Baseline released fraction of the stratum (unperturbed, equal-hospital mean)}} \\
G & 0.8017 & 0.4335 & 0.0000 \\
MAP & 0.8938 & 0.5694 & 0.0047 \\
L-fixed & 0.9096 & 0.7089 & 0.1616 \\
H & 0.8628 & 0.5547 & 0.0012 \\
\addlinespace
\multicolumn{4}{@{}l}{\emph{Worst-case changed fraction of the stratum [hospital-bootstrap interval]}} \\
G & 0.0069 [0.0000, 0.0198] & 0.0051 [0.0000, 0.0148] & 0.0000 [0.0000, 0.0000] \\
MAP & 0.0668 [0.0368, 0.0991] & 0.0628 [0.0494, 0.0786] & 0.0049 [0.0004, 0.0118] \\
L-fixed & 0.0814 [0.0554, 0.1095] & 0.0876 [0.0734, 0.1022] & 0.0804 [0.0628, 0.0994] \\
H & 0.1871 [0.1325, 0.2426] & 0.1312 [0.1103, 0.1526] & 0.0011 [0.0001, 0.0025] \\
\addlinespace
\multicolumn{4}{@{}l}{\emph{Share of all changed cards falling in the stratum}} \\
G & 0.3707 & 0.6293 & 0.0000 \\
MAP & 0.0493 & 0.9187 & 0.0320 \\
L-fixed & 0.0446 & 0.6111 & 0.3443 \\
H & 0.1014 & 0.8847 & 0.0139 \\
\addlinespace
\multicolumn{4}{@{}l}{\emph{Vulnerable under at least one alternative, fraction of the stratum}} \\
G & 0.0069 & 0.0051 & 0.0000 \\
MAP & 0.0668 & 0.0840 & 0.0065 \\
L-fixed & 0.0814 & 0.1264 & 0.1312 \\
H & 0.1871 & 0.1619 & 0.0018 \\
\addlinespace
\multicolumn{4}{@{}l}{\emph{Hospital-level SD of the per-hospital worst-case changed fraction}} \\
G & 0.0380 & 0.0286 & 0.0000 \\
MAP & 0.0990 & 0.0455 & 0.0194 \\
L-fixed & 0.0839 & 0.0451 & 0.0577 \\
H & 0.1714 & 0.0675 & 0.0038 \\
\bottomrule
\end{tabular}
\caption{Sensitivity by within-hospital stratum of frozen predicted risk on
$W_j$, 120 labels; cut-offs fixed before inspection.}
\label{tab:riskstrata}
\end{table}

\section{Implementation verification}
\label{sec:verify}

Sixty-three tests cover: explicit enumeration of every one-label flip against
the count reduction at $K=0,1,2,n-1,n$ and near the operating boundary, on
fitted parameters \emph{and} masks \emph{and} statuses; that the penalised score
equation is solved on the summed-likelihood scale, and that a mean-scale penalty
gives a different root; that class-weighted or variable-slope fits leave the
reduction path rather than falsely passing it; that two label vectors with the
same $K$ but different event positions give different fitted slopes, so
equal-$K$ alternatives must not be merged once the slope is fitted; that support
is recomputed for every arm, including supported-to-unsupported and
unsupported-to-supported transitions of the source map; that $F$ and $V$ are not
interchangeable and that the coverage-distance shortcut fails on non-nested
masks; that an empty release preserves NA risk while identical eligible masks
give a genuine zero; that the corrected source artefacts remain byte-identical
and no evaluation outcome enters threshold selection; and that the optimised
threshold selector is identical to the reference implementation on twelve random
problems. Tests establish mathematical and implementation correctness under the
stated inputs; their count is not evidence of clinical effectiveness.

\section{Retained qualifications from the corrected study}
\label{sec:qualif}

These qualifications attach to analyses this paper relies on and are retained
verbatim in force.

\begin{itemize}\itemsep2pt
\item The corrected comparisons \textbf{did not establish a distinct advantage}
      of the hierarchical update over source-centred penalised recalibration.
      Rounded zero contrasts establish neither equality nor equivalence; no
      equivalence margin was declared.
\item H's empirical joint-pass count and the historical exact-binomial
      (Clopper--Pearson) classification are different endpoints, and at 120 labels they point in
      opposite directions (23 versus 8 of 36 hospitals for H, 20 versus 12 for
      G). The Clopper--Pearson card-independence interpretation is not valid
      under repeated cards per patient (mean 2.89 cards, median within-patient
      ICC $0.39$).
\item On the mean of the paired per-hospital $q_{\mathrm{emp}}$ differences the
      H-minus-G gain is $+0.068$ $([-0.060,+0.205])$ and the median is $0.000$
      $([-0.02,+0.04])$; neither confidence interval excludes zero. This secondary mean
      interval is reported because a median-contrast interval cannot support or
      refute a mean claim.
\item The operational-state decomposition categories are not independent causal
      mechanisms, and the earlier bounded simulation \textbf{did not reproduce}
      H's corrected clinical budget curve (1 of 12 synthetic cells matched).
\item The site-selection gain remains uncertain: $+0.0286$
      $([-0.0218,+0.1057])$ over a fixed comparator that differs by fold.
\item No clinician-adjudicated release-safety label exists in this work.
\end{itemize}

\section{Claim classification}
\label{sec:claims}

Every central statement is classified as a formal result, a verified empirical
result, an assumption or an interpretation in
\texttt{review\_package/stage4/claim\_evidence\_matrix.md}, together with the
evidence file behind each and what it does not establish. Exactness is bounded
to the finite one-label family and to the audited objects; no firstness and no
distribution-free safety claim is made.

\section{Reproducibility}
\label{sec:repro}

Frozen plan \texttt{results/stage4\_label\_audit/analysis\_plan.json}
(SHA-256 \texttt{c167182d}\dots), fingerprinted before any new result was
inspected. Reproduction, in order:

\begin{center}\small
\begin{tabular}{@{}ll@{}}
\toprule
Step & Script \\
\midrule
replay + exact one-label audit & \texttt{s4\_01\_replay\_and\_audit.py} \\
patient-deletion sensitivity & \texttt{s4\_02\_patient\_deletion.py} \\
contrasts and diagnostics & \texttt{s4\_03\_aggregate.py} \\
bounded dependence check & \texttt{s4\_04\_shared\_patient\_check.py} \\
figure and tables & \texttt{s4\_05\_figures\_tables.py} \\
post hoc slope ablation & \texttt{s4\_06\_slope\_ablation.py} \\
verification & \texttt{pytest test\_stage4\_label\_audit.py} \\
post hoc diagnostics (Appendices~\ref{sec:unit}--\ref{sec:grid}) & \texttt{rb\_*.py}, each with its own manifest \\
\bottomrule
\end{tabular}
\end{center}

Every stage writes a timestamped, never-overwritten directory with a manifest
recording commit, configuration hash, seed, dataset versions, source-database
fingerprint, command and environment. Aggregate outputs are collected under
\texttt{review\_package/stage4/} in that record.

\end{document}